\documentclass[letterpaper]{article} 
\usepackage[preprint]{aaai2027}  
\usepackage[hyphens]{url}  
\usepackage{graphicx} 
\usepackage{natbib}  
\usepackage{caption} 
\usepackage{amssymb}
\usepackage{amsmath}
\usepackage{dsfont}

\usepackage{algorithm}
\usepackage{algorithmic}

\newcommand{\later}[1]{{}}

\usepackage{newfloat}
\usepackage{listings}
\DeclareCaptionStyle{ruled}{labelfont=normalfont,labelsep=colon,strut=off} 
\floatstyle{ruled}
\newfloat{listing}{tb}{lst}{}
\floatname{listing}{Listing}

\usepackage{booktabs}

\usepackage{tikz}
\usetikzlibrary{decorations.pathreplacing}

\definecolor{winA}{RGB}{0,114,178}   
\definecolor{winB}{RGB}{213,94,0}    
\definecolor{winC}{RGB}{0,158,115}   

\title{Tabular Foundation Models for Time Series Segmentation: \\A Case Study in Subsurface Stratification}
\author{
    Elina Syrri\textsuperscript{\rm 1},
    Tom Van Haren\textsuperscript{\rm 2},
    Jessa Bekker\textsuperscript{\rm 1},
    Vincent Derkinderen\textsuperscript{\rm 1}
}
\affiliations{
    \textsuperscript{\rm 1}KU Leuven, Department of Computer Science, Leuven, Belgium\\
    \textsuperscript{\rm 2}Flemish Institute for Technological Research, VITO\\
    first.last@\{kuleuven,vito\}.be
}

\begin{document}
\maketitle
\begin{abstract}
Tabular foundation models (TFMs) predict labels for unseen instances without task-specific training, by using labelled rows as context. Beyond tabular data, TFMs have been extended successfully to time series forecasting and classification, but their application to segmentation remains underexplored. Segmentation requires two properties that TFMs do not provide out of the box: temporal information, because they treat rows as an unordered set, and label persistence, because they predict each row independently. We propose a neurosymbolic TFM approach that includes both properties at inference time. Window features give each row information from its neighbouring steps, and a symbolic decoder enforces label persistence on the TFM predictions.
We evaluate the approach on subsurface stratification, the geological task of identifying layers from signals measured over depth. By substituting depth for time, stratification is formulated as a time series segmentation task. On synthetic and real data, our approach outperforms or matches segmentation models, despite only using simple domain knowledge. 
Our insight suggests that imposing symbolic structure at inference time is enough to turn TFMs into competitive segmenters, a route that may extend to other segmentation tasks. 
\end{abstract}

\section{Introduction}

Tabular Foundation Models (TFMs) have demonstrated state-of-the-art results in tabular classification, challenging well-established methods such as gradient-boosted trees~\cite{hollmann2023tabpfn}. In addition, TFMs do not require a task-specific training phase, since they predict labels of new rows directly from a set of labelled examples given as input, a paradigm known as in-context learning. This paradigm with TFMs has been extended to time series forecasting~\cite{tabtsforecasting} and classification~\cite{rocketpfn, merlin2027ts2tabpfn, kuken2026timee}, where they compete with specialized time series models. Time series segmentation, where each time step is assigned a label, could also benefit from TFMs, since a new segmentation task would no longer require training a new model. Their application to segmentation, however, remains underexplored.

Time series segmentation calls for models with two properties: \emph{temporal information} and \emph{label persistence}. Segmentation models, such as U-Time~\cite{utime} and MS-TCN++~\cite{mstcn}, have both. First, they take advantage of \emph{temporal information}: they use the entire time series as input and compute each prediction from a wide temporal context. Second, they encourage \emph{label persistence}: neighbouring predictions share similar input, and therefore tend to agree. This tendency does not always prevent oversegmentation, so models like MS-TCN++ further reinforce this persistence by refining their predictions  with a smoothing loss that penalises label changes between adjacent predictions during training.

The most direct way to apply a TFM to segmentation is to cast the task as tabular classification with one row per time step and one column per channel. This formulation has neither the property of \emph{temporal information} nor of \emph{label persistence}. 
First, TFMs treat input rows as an unordered set. Their predictions are by design invariant to row permutations. Features can add temporal structure, but the architecture still has no notion of temporal locality~\cite{tabpfn25}.
Second, no component encourages adjacent labels to agree, because each row is predicted independently~\cite{tabpfn25}. 
As a result, directly applying TFMs fragments the sequence into short segments.
\begin{figure}[t]
\centering
\includegraphics[width=\columnwidth]{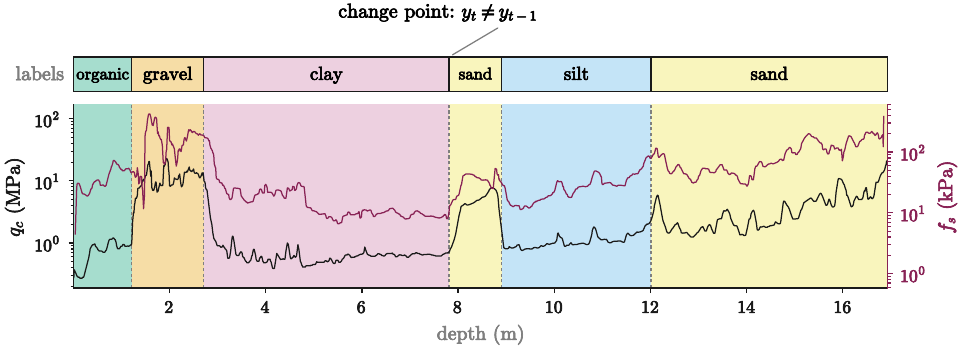}
\caption{Stratification of a CPT profile cast as a time series. A probe pushed into the ground records cone tip resistance $q_c$ (black, left axis) and sleeve friction $f_s$ (red, right axis) every $0.01$\,m, giving a two-channel signal over depth. The labels give the dominant soil type at each depth step. The profile comes from the database of \citet{austriancpts}.}
\label{fig:str-example}
\end{figure}

We argue that \emph{temporal information} and \emph{label persistence} can be achieved without changing the model, through a neurosymbolic approach. On the input side, features over a surrounding window encode every step, so the TFM can label the row using information from the neighbouring time steps. On the output side, a symbolic decoder combines the model predictions with prior knowledge about how labels follow each other. Decoding classifier outputs in this way is an established technique in segmentation~\cite{example_decoding, viterbi_speech_recognition}. 
We further show that for the case of tabular models this is an advantageous component. The neural model thus estimates the label at each step, while the symbolic decoder 
imposes the domain knowledge. 

We test our approach on the geological task of subsurface stratification obtained from cone penetration test (CPT) profiles. 
Each CPT profile is a multichannel signal over depth, by substituting depth for time, we formulate stratification as time series segmentation. Each segment then corresponds to a subsurface layer.
In stratification, label persistence has a physical meaning: subsurface layers are thick and a profile contains only a few long segments.
We evaluate on synthetic and real CPT data, comparing against supervised baselines ranging from gradient-boosted trees to neural segmentation models. 

Our findings indicate that in the context of subsurface stratification, a TFM with window features, a simple label-persistence rule at inference, and no task-specific training matches or outperforms segmentation models trained on the task. 

\section{Preliminaries}

\paragraph{Subsurface stratification.}
Subsurface stratification describes the arrangement of sediment and rock in successive layers. In lithostratigraphic terms, the units are distinguished  based on their lithological properties, such as grain size and composition. Geologists  identify and correlate these units using a range of data sources, including borehole logs, soil samples, and cone penetration tests (CPTs).
 
\paragraph{Cone penetration test.} A CPT measures the mechanical response of the subsurface as an instrumented cone is pushed vertically into the ground at a controlled rate. The two primary measurements in an electrical CPT are cone tip resistance $q_c$ and  sleeve friction $f_s$. Changes in these measurements with depth reflect changes in sediment properties and help identify lithostratigraphic boundaries. In this study, each CPT profile is represented at regular depth intervals with $d$ channels, as illustrated in Figure~\ref{fig:str-example}. 

\paragraph{Time series.}
A multivariate time series of length $T$ and channels $d$ is an ordered sequence $\mathbf{x} = (\mathbf{x}_1, \dots, \mathbf{x}_T)$ with $\mathbf{x}_t \in \mathbb{R}^d$. Since we cast subsurface stratification to time series segmentation, in practice, the $t$ time steps relate to the depth of a CPT profile, and $d$ is the number of measured features.
Following \citet{ermshaus2023clasp}, we regard $\mathbf{x}$ as the observable output of a process that at each step occupies one of a finite set of discrete states. In the subsurface stratification task, these states correspond to subsurface classes that we are segmenting.

\paragraph{Segmentation as dense prediction.}
We formulate segmentation as dense prediction. Given a set of labelled CPT profiles $\mathcal{D} = \{(\mathbf{x}^{(i)}, \mathbf{y}^{(i)})\}_{i=1}^{N}$, the goal is a segmentation model $f : \mathbb{R}^{T \times d} \to \{1, \dots, K\}^{T}$ that
assigns to an unseen profile $\mathbf{x}$ a label sequence $\mathbf{y} = (y_1, \dots, y_T)$, where $y_t$ is the class at step $t$. 
This is the one-dimensional analogue of semantic image segmentation, with labels assigned per step rather than per pixel~\citep{ding2023temporal}. 
Segments and change points are induced by the labels: a segment is a maximal run of
consecutive steps sharing the same label, and a change point is a step $t$ such that $y_t \neq y_{t-1}$. This formulation is equivalent to specifying the change points together with the label of each segment.

\paragraph{In-context prediction.}
A tabular foundation model (TFM) is a pretrained model $q_\theta$ that predicts the label of a query row from a context of $M$ labelled rows. 
Given a context $\mathcal{C} = \{(\mathbf{z}^{(j)}, y^{(j)})\}_{j=1}^{M}$ of feature vectors $\mathbf{z}^{(j)}$ with labels $y^{(j)} \in \{1, \dots, K\}$, and a query row $\mathbf{z}^\ast$, it predicts $y^\ast$ by outputting a probability $p_k$ for each class $k$, 
\begin{equation}
  p_k = q_\theta(y^\ast {=} k \mid \mathbf{z}^\ast, \mathcal{C}), \qquad k = 1, \dots, K,
\end{equation}
with $\sum_{k=1}^{K} p_k = 1$. The parameters $\theta$ are fixed after pretraining, and a new task is specified entirely by context $\mathcal{C}$.
In TFMs, such as TabPFN \citep{hollmann2023tabpfn, tabpfn3.5}, query rows attend to $\mathcal{C}$, but not to one another. This means several queries can be predicted in one forward pass, but each is predicted independently given $\mathcal{C}$.

\section{Method}
We propose a new time series segmentation method that uses the predictions of a tabular foundation model, while addressing the two shortcomings of TFMs: lack of temporal information and of label persistence. To provide temporal information, we represent each time step $t$ using features of the window surrounding it (Figure~\ref{fig:data-format}; Section~\ref{sec:tabular}). Each prediction then has access to local temporal information. To impose label persistence, we decode the per-step class probabilities of the TFM, with transition probabilities that encode the prior knowledge of label persistence (Section~\ref{sec:decoding}).

\subsection{ Constructing the input table for TFM}
\label{sec:tabular}

We augment the features of a time step with local temporal information, that can be used by the TFM to predict more accurately. \later{In a conference version, we should empirically verify this (so performance without Viterbi, $z_t$ versus $x_t$).}
For each step $t$, let $W_t = (\mathbf{x}_{t-r}, \dots, \mathbf{x}_{t+r})$ denote the window of length $L = 2r + 1$ centred on $t$. To handle edges, we pad the beginning and end of each time series by repeating their first and last values respectively.
We augment step $t$, describing it as
\begin{equation}\label{eq:encoding_z}
  \mathbf{z}_t = \big[\, \mathbf{x}_{t} \,;\, h(W_t) \,\big],
\end{equation}
which concatenates two parts. The first contains the raw channel values at $t$.
The second, $h(W_t)$, contains summary statistics over the full window, computed with tsfresh~\cite{tsfresh}, which automatically calculates features from raw time series, such as min, max, autocorrelation. 

\begin{figure}[t]
    \centering
    \includegraphics[width=\columnwidth]{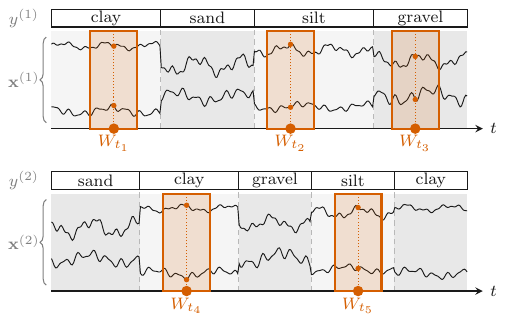}
    \caption{Sampling process of $M$ time steps uniformly from the training set. For each point, we consider the centered window $W_{t}$ of length $L$. We calculate for each window the tsfresh features $h(W_t)$.}
    \label{fig:data-format}
\end{figure}

To construct the context $\mathcal{C} = \{(\mathbf{z}^{(j)}, y^{(j)})\}_{j=1}^{M}$ for our TFM, we sample $M$ time steps of all profiles in our training set, $\mathcal{D} = \{(\mathbf{x}^{(i)}, \mathbf{y}^{(i)})\}_{i=1}^{N}$, and draw them uniformly at random without replacement, as illustrated in Figure~\ref{fig:data-format}. 
Using a sampled subset rather than all rows keeps inference efficient while losing little information. \later{experiment opportunity: performance when reducing context.}
Indeed, prior works on TFMs have shown that they work well even with small contexts~\cite{compressing_tabfms_context, ogpfn}, and work such as \citet{overlappingwindsgain} have observed that non-overlapping windows achieve the same performance as overlapping ones.

\later{This resembles and would be nice to be verified with some datasets with timestep supervision. It would be really cool to show we can do same performance with less data as RQ4}

To segment a test profile, we use the same encoding $\mathbf{z}_t$ as in Eq.~\eqref{eq:encoding_z} to convert every single time step $t$ and feed it into a TFM. A TFM predicts every row independently, in parallel, using the same context $\mathcal{C}$ we constructed earlier. 
\begin{equation}\label{eq:p_t_k}
  p_{t,k} = q_\theta(k \mid \mathbf{z}_t, \mathcal{C}), \quad t = 1, \dots, T,\;
  k = 1, \dots, K,
\end{equation}
This is a single forward pass for all steps at once and no learning takes place.

The standard decision rule for a classifier, to go from probability distribution to decision, is to use $\hat{y}_t = \arg\max_k p_{t,k}$. This is optimal for each step in isolation, but it ignores the temporal aspect of our segments. That is, it ignores label persistence and tends to produce many short spurious segments. We address this using a symbolic decoder.

\subsection{Symbolic decoding}
\label{sec:decoding}
\begin{figure}[t]
  \centering
\includegraphics{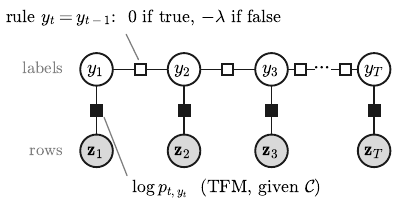}
  \caption{Symbolic decoding of Eq.~\eqref{eq:viterbi-objective} as a linear-chain CRF. Each label $y_t$ receives
  the score $\log p_{t,y_t}$ (black squares) that the TFM computes from row $\mathbf{z}_t$ (shaded) and
  context $\mathcal{C}$. Neighbouring labels share the rule $y_t = y_{t-1}$ (white squares), which is $0$ if true
  and $-\lambda$ if false. The decoded labelling maximises the sum of all scores.}
  \label{fig:decoding}
\end{figure}

Time steps are not independent of one another; neighbouring labels nearly always have an equivalent label, $y_t = y_{t-1}$. To use this knowledge, we model the label sequence $\mathbf{y} = (y_1, \dots, y_T)$ jointly using a linear-chain conditional random field (CRF)~\cite{crf}, 
\begin{equation}
  \tilde{p}(\mathbf{y} \mid \mathbf{z}) \;\propto\;
  \prod_{t=1}^{T} p_{t,y_t} \prod_{t=2}^{T} A_{y_{t-1} y_t},
  \label{eq:crf}
\end{equation}
where we write $\tilde{p}$ to distinguish the sequence model from the
per-step classifier predictions. It combines two factors, and is visualized in Figure~\ref{fig:decoding}.

\paragraph{Per-step factor.}
The first factor $p_{t,y_t}$ are the TFM predictions, obtained in Section~\ref{sec:tabular}. TFM assigns a score for each label $y_t$ separately. 

\paragraph{Transition factor.}
The factor $A_{ij}$ is the probability that label $i$ at step $t-1$ is followed by label $j$ at step $t$, and is where we encode prior knowledge about the temporal structure. To encode label persistence, we use a sticky transition matrix,
\begin{equation}
  A_{ij} =
  \begin{cases}
    \rho & \text{if } i = j,\\[2pt]
    \dfrac{1-\rho}{K-1} & \text{otherwise},
  \end{cases}
  \label{eq:sticky}
\end{equation}
where $\rho$ is the probability that a label persists to the next time step. 
\paragraph{Computing the switching cost $\lambda$.} Under Eq.~(\ref{eq:sticky}), the transition factor depends only on the number of label changes $n(\mathbf{y})=\sum_{t=2}^{T} \mathds{1}[y_t \neq y_{t-1}]$ of the $T-1$ transitions, so: 
\begin{align}
  \prod_{t=2}^{T} A_{y_{t-1} y_t}
  &= \rho^{\,T-1-n(\mathbf{y})} \Big(\tfrac{1-\rho}{K-1}\Big)^{n(\mathbf{y})} \notag \\
  &= \rho^{\,T-1}\, e^{-\lambda\, n(\mathbf{y})}, \label{eq:switching-cost} \\[3pt]
  \lambda &= \log \tfrac{\rho\,(K-1)}{1-\rho}
  \;\Longleftrightarrow\;
  \rho = \big(1 + (K-1)e^{-\lambda}\big)^{-1} \notag
\end{align}
Every label change $n(\mathbf{y})$ thus multiplies the score of the sequence by $e^{-\lambda}$. $\lambda$ acts as the cost of switching states. We therefore parametrize $A$ through this switching cost $\lambda \geq 0$. 
Substituting the results of Eq.~\eqref{eq:switching-cost} to Eq.~\eqref{eq:crf}, $A$ becomes proportional to
\begin{equation}
  \psi(i,j) =
  \begin{cases}
    1 & \text{if } i = j,\\
    e^{-\lambda} & \text{otherwise},
  \end{cases}
  \label{eq:psi}
\end{equation}
Every sequence contains $T-1$ transitions. Replacing $A$ by $\psi$ divides the score of every sequence, and hence also their sum over all label sequences, by $\rho^{T-1}$. The normalized distribution $\tilde{p}(\mathbf{y} \mid \mathbf{z})$ is therefore unchanged:
\begin{equation}
  \tilde{p}(\mathbf{y} \mid \mathbf{z}) \;\propto\;
  \prod_{t=1}^{T} p_{t,y_t} \prod_{t=2}^{T} \psi(y_{t-1}, y_t).
  \label{eq:crf-psi}
\end{equation}

\paragraph{Inference.}
We predict the most probable label sequence under Eq.~\eqref{eq:crf-psi}.
Taking logarithms, $\log \psi(y_{t-1},y_t)$ is $0$ when the label stays the
same and $-\lambda$ when it changes, so
\begin{equation}
  \hat{\mathbf{y}}
  = \operatorname*{arg\,max}_{y_{1:T} \in \{1,\dots,K\}^T}
    \sum_{t=1}^{T} \log p_{t,y_t}
    - \lambda \sum_{t=2}^{T} \mathds{1}[y_t \neq y_{t-1}].
  \label{eq:viterbi-objective}
\end{equation}
The first term rewards agreeing with the TFM predictions at every time step; the second penalises $\lambda$ for every label change. 
Setting $\lambda = 0$ ($\rho = 1/K$) is identical to the argmax approach. 

We solve Eq.~\eqref{eq:viterbi-objective} exactly with the Viterbi algorithm~\citep{ogviterbi}.
Since every label change has the same cost $\lambda$, each step only needs the best score of the previous step over all labels rather than over all $K^2$ label pairs, which reduces the cost from $\mathcal{O}(TK^2)$ to $\mathcal{O}(TK)$. We select $\lambda$ via a grid search on the validation set (Section~\ref{sec:setup}).

\section{Experiments}
\label{sec:setup}
We identified two properties that a TFM lacks for segmentation: temporal information and label persistence. We evaluate how well the encoding (Section~\ref{sec:tabular}) and the decoder (Section~\ref{sec:decoding}) restore them, measuring segmentation performance against per-step and sequence-level baselines. We investigate experimentally the following questions:
\begin{itemize}
    \item[]\textbf{Q1.} With window features but without decoding, how accurately does a TFM segment compared with window classifiers and sequence segmentation models?
    \item[]\textbf{Q2.} How much does a decoder that imposes label persistence improve each model? Is the decoded TFM competitive with the decoded baselines?
\end{itemize}

\subsection{Experimental Setup}

\subsubsection{Datasets.}
Table~\ref{tab:data} summarises the datasets that we use for our experiments, as well as their splits. Both datasets contain CPT measurements and include the same four features: sleeve friction $f_s$, cone tip resistance $q_c$ and their rolling standard deviations. 

The first dataset is synthetic and is generated from summary statistics of real CPTs provided by VITO (Appendix~\ref{app:synthds}). 
Each depth sample is labelled by the geological unit it belongs to, giving $K = 10$ classes. 

For the second dataset, we use the public database of ~\citet{austriancpts} and follow the setup of~\citet{cptstudy}. Each sample is labelled with the dominant sediment class of its standardised description (EN ISO~14688-1), plus one class for everything that is not natural material, resulting in $K = 6$. The ground truth labels of the CPT are noisy and CPTs from nearby locations share labelling conventions. We therefore take all test profiles from a held-out region, so that the test set measures performance under domain shift.

\begin{table}[H]
    \centering
    \small
    \begin{tabular}{lcccc}
        \toprule
        Dataset & $K$ & Profiles & Length & Changes \\
        \midrule
        Synthetic & 10 & 20 / 20 / 50  & 1109 & 3.38 \\
        Real      &  6 & 294 / 73 / 123 & 1798 & 3.25 \\
        \bottomrule
    \end{tabular}
    \caption{Dataset statistics: $K$ number of classes, profiles per split (train / val / test), mean profile length in time steps, mean number of class changes per profile over the whole dataset.}
    \label{tab:data}
\end{table}

\subsubsection{Baselines.}
All baselines access the same training data.
Every model is evaluated both with the per-step argmax and with the decoder of Section~\ref{sec:decoding}. Baselines can be divided into two groups: window classifiers, which predict each label from a window (containing either the encoding of Eq.~\ref{eq:encoding_z} or raw values), and sequence segmenters, which take an entire profile as input and predict a label for every step conditioned on the whole sequence.

As window classifiers, we use XGBoost~\cite{xgboost}, random forest~\cite{randomforest}, and InceptionTime~\cite{inceptiontime}. The first two use the same features as TFM and are trained twice, on the TFM's 4,000 context rows and on all training steps. The latter is a convolutional time series classifier trained on profile windows of size $L = 101$. 

As sequence segmenters, we use U-Time~\cite{utime}, a convolutional encoder-decoder model, designed specifically for time series segmentation, and MS-TCN++~\cite{mstcn}, a multi-stage temporal convolution model originally designed for temporal action segmentation. 
Both models take entire profiles with raw values as input. The latter is trained both with its original loss (cross-entropy plus an MSE smoothing term) and with cross-entropy only. As hyperparameters, the author-recommended settings were used, with minor exceptions included in Appendix~\ref{app:details}.
\begin{table*}[hbt!]
\centering
\small
\begin{tabular}{l cc cc}
\toprule
 & \multicolumn{2}{c}{Synthetic} & \multicolumn{2}{c}{Real} \\
\cmidrule(lr){2-3} \cmidrule(lr){4-5}
Model & Argmax & Decoded & Argmax & Decoded \\
\midrule
TFM (ours)                    & 0.517 $\pm$ 0.001 & \textbf{0.865 $\pm$ 0.008} & 0.049 $\pm$ 0.004 & \textbf{0.293 $\pm$ 0.034} \\
\midrule
XGBoost (4k)                  & 0.405 $\pm$ 0.014 & 0.828 $\pm$ 0.009 & 0.024 $\pm$ 0.004 & 0.260 $\pm$ 0.005$^\dagger$ \\
XGBoost (full)                & 0.420 $\pm$ 0.025 & 0.824 $\pm$ 0.009 & 0.028 $\pm$ 0.002 & 0.249 $\pm$ 0.017$^\dagger$ \\
Random forest (4k)            & 0.534 $\pm$ 0.021 & 0.859 $\pm$ 0.020$^\dagger$ & 0.034 $\pm$ 0.006 & 0.266 $\pm$ 0.027$^\dagger$ \\
Random forest (full)          & 0.532 $\pm$ 0.021 & 0.853 $\pm$ 0.009$^\dagger$ & 0.038 $\pm$ 0.001 & 0.259 $\pm$ 0.016$^\dagger$ \\
InceptionTime                 & 0.610 $\pm$ 0.021 & 0.807 $\pm$ 0.017 & 0.090 $\pm$ 0.008 & 0.245 $\pm$ 0.023 \\
\midrule
U-Time                        & 0.585 $\pm$ 0.028 & 0.773 $\pm$ 0.024 & 0.123 $\pm$ 0.015 & 0.232 $\pm$ 0.039 \\
MS-TCN++ (CE only)            & 0.667 $\pm$ 0.044 & 0.728 $\pm$ 0.050 & 0.168 $\pm$ 0.072 & 0.223 $\pm$ 0.055 \\
MS-TCN++ (CE + smoothing)     & \textbf{0.700 $\pm$ 0.046} & 0.769 $\pm$ 0.043 & \textbf{0.218 $\pm$ 0.002} & 0.268 $\pm$ 0.023 \\

\bottomrule
\end{tabular}
\caption{Segmental F1@0.5 on the test profiles (mean $\pm$ std over three seeds), without decoding
(argmax) and with the decoder of Section~\ref{sec:decoding}. Best per column in bold;$^\dagger$ denotes not significantly worse than the best using the two-sided Wilcoxon signed-rank test $p \geq 0.05$ (on real data: over the means of the 51 locations, since profiles from one location are not independent).}
\label{tab:main}
\end{table*}

\subsubsection{Metrics.}
Following~\citet{segf1}, we use an intersection over union (IoU) segmental F1 score. This metric is standard in temporal action segmentation and accounts for both the alignment and the overlap of segments. For each predicted segment, it computes the IoU with the true segments of the same class. A prediction counts as a true positive if its IoU with a not yet matched true segment exceeds a threshold $k$ and as a false positive otherwise. 
True segments left unmatched count as false negatives, and the F1@$k$ score follows from the resulting precision and recall. A full set of metrics is reported in Appendix~\ref{app:metrics}. 

\subsubsection{Setup.}
For our method, we use TabPFN-3.5~\cite{tabpfn3.5} without any fine-tuning. Based on an exploratory search on the validation set, we chose for the TFM: context size of 4,000 steps, which is drawn uniformly from all training profiles, and 104 features (4 raw values and 100 tsfresh features). The draw is repeated until every class is present. The size of each sampled window is $L =101$. For each model and feature set, $\lambda$ is chosen from a grid of 15 values to maximize the mean boundary F1 score on the validation set. The grid includes also $\lambda=0$, so per-step argmax is an option. More details in Appendix~\ref{app:details}.

\subsection{Experimental Results}

\paragraph{Q1: The encoded TFM against the baselines.}
We first consider the argmax columns of Table~\ref{tab:main}. With the proposed encoding the TFM performs on par with the random forest on both datasets (0.517 vs. 0.534 on synthetic) and better than XGBoost.  Performance increases with the amount of temporal structure a model can exploit. InceptionTime, which learns features from raw windows, and U-Time, which labels whole profiles, both perform better than the window classifiers. Following up, MS-TCN++ with its smoothing loss scores highest on both datasets (0.700 and 0.218). The performance on the real data is worse for all models, but the ranking is the same in both datasets. The low scores reflect highly fragmented predictions across models. The TFM predicts $\approx14$ and $\approx45$ changes per test profile on average against the mean changes 3.3 and 3.5 on the true test ones. MS-TCN++ with the smoothing loss is the least affected ($\approx6$ and $\approx9$ changes). Training the tree-ensembles on all training rows instead of the TFM's 4,000 context rows does not improve their performance, likely because the additional rows come from the same profiles and overlapping windows and therefore they add little information. \emph{With window features alone, the TFM segments as accurately as the other window classifiers, but like all models in this category, performance is worse than models that exploit more temporal structure.} We further show the importance of temporal information in TFMs by using different inputs in Appendix~\ref{app:input_ablation}. 

\paragraph{Q2: Decoding the TFM and the baselines.}
Decoding substantially improves every model on both datasets, but by very different amounts (Table~\ref{tab:main}). The window classifiers gain the most (+0.32 to +0.42 on synthetic and +0.22 to +0.24 on real data), with the TFM at +0.35 and +0.24.
InceptionTime (+0.20 and +0.16) and U-Time (+0.19 and +0.11) gain less, and both variants of MS-TCN++ the least. The gains mirror the ranking of Q1: the less temporal structure a model captures by itself, the more it benefits from decoding. After decoding, the TFM reaches the highest mean score on both datasets (0.865 and 0.293). 
On synthetic data it performs better than XGBoost, InceptionTime and all sequence segmentation models, and on par with the random forest (0.859). On real data it  outperforms InceptionTime and all sequence segmentation models, while the decoded tree ensembles are not worse. \emph{Decoding is the component that turns window classifiers into competitive segmenters: it benefits them far more than the sequence models, and the decoded TFM is the best model on both datasets, matched only by the decoded tree ensembles.}

Decoding does not, however, replace a temporal training objective. Decoding MS-TCN++ trained with cross-entropy only brings it close to the level of the smoothed model without decoding, and both variants gain about the same from decoding, so the two effects add up. 

\section{Related Work}
\subsection{Tabular foundation models for time series}
TFMs inherently lack temporal structure, so extending tabular foundation models to time series requires adding a temporal component through feature engineering. For the forecasting task, ~\citet{tab4forecastingog, tabtsforecasting} turn each time step into a row of temporal features, such as running index, calendar and seasonal features, covariates, and then predict each future step independently. 
For classification, \citet{merlin2027ts2tabpfn} encode each series as a fixed size vector using established time series transformations such as catch22, tsfresh and MultiRocket, and classify the whole time series in context with TabPFN. There are several concurrent works that follow a similar approach~\cite{masht, rocketpfn}. On the contrary, TimEE~\citep{kuken2026timee} does not use engineered features to impose the temporal structure, instead they pretrain the model on synthetic time-series classification datasets. 
These methods output either one real value per future time step or one class label per time series. 
Segmentation instead requires a label for every time step of the series. We addressed it with a TFM where temporal information enters through window features and the consistency between labels is imposed at inference by decoding, instead of learning it using pretraining or by a training loss function.
Closest to our work,~\citet{kazemi2026hybrid} classify non-overlapping segments with TabPFN for sleep staging and smooth predictions with a trained HMM. Instead, we label every time step from overlapping windows and compare against trained segmentation models using the same decoder.

\subsection{Time series segmentation}
Supervised time series segmentation, also referred to as dense labelling, assigns a class label to each time step. It differs from change point detection~\cite{cpd_survey}, which locates boundaries without labelling the segments and is usually unsupervised. A common approach slides a fixed-size window over the series and predicts one label per window. Windows that cross a boundary then receive a single label even though they contain several classes~\cite{dense_labelling}. Dense labelling networks avoid this by predicting a label for each time step directly, using fully convolutional~\cite{dense_labelling}, U-Net-based~\cite{utime} or convolutional-recurrent~\cite{prectime} architectures. Per-step predictions tend to break into many short segments. Methods counter this during training, for example with a smoothing loss~\cite{mstcn}. Our approach, in contrast, is never trained on the segmentation task and counters fragmentation only at inference, while still being competitive with these trained models. 

\subsection{Subsurface stratification}
CPT-based stratification has traditionally used  soil behaviour type charts~\cite{robertson_updated} to classify each depth measurement from cone resistance and friction ratio. These charts provide an empirical indication of soil behaviour and are commonly used to support the interpretation of subsurface layering. Machine learning methods have also been applied to classify soil types from CPT data. Classifiers such as random forests, support vector machines and neural networks have been trained on CPT databases to predict soil classes at individual depth steps~\cite{cpt_ml, cpt_study_ml}. \citet{cpt_ml} predict a soil class for each depth step, but do not group the predictions into layers, while \citet{cptstudy} derive layer boundaries by smoothing the per-step predictions over depth with kernel density estimates. Our approach also predicts labels at individual depth steps, but uses in-context learning without task-specific training and applies a symbolic decoder to produce stratigraphically coherent layer sequences.

\section{Conclusion and Future Work }
We studied whether a tabular foundation model, used in context without task-specific training, can segment CPT profiles for subsurface stratification. Given window features, a TFM classifies each step about as well as other window classifiers, but its predictions are highly fragmented. A decoder that imposes label persistence at inference resolves fragmentation: window classifiers, the TFM among them, gain far more from decoding than sequence models, and the decoded TFM matches or outperforms task-specific segmentation models on both synthetic and real data. Thus, simple domain knowledge, added at inference, is enough to turn a TFM into a competitive segmenter in this setting. Because this study covers a single application, whether the finding generalises remains open.

\section*{Acknowledgments}
This research has received funding from the Flemish Government under the “Flanders Artificial Intelligence Research program”. It was co-funded by the European Union (ERC, DeepLog, 101142702). Views and opinions expressed are however those of the author(s) only and do not necessarily reflect those of the European Union or the European Research Council. Neither the European Union nor the granting authority can be held responsible for them.

We thank Luc De Raedt for his advice on this work and Pieter Jan Kerstens for the fruitful discussions.

\bibliography{aaai2027}
\clearpage
\appendix


\section{Synthetic Dataset Construction}
\label{app:synthds}
Each synthetic profile is a depth-indexed time series ($\Delta z = 0.02$ m) with two channels, cone resistance $q_c$ and sleeve friction $f_s$, and a layer label at every step. Profiles are generated in two stages from data provided by VITO: six real labelled profiles (CPTs) and per-layer-type percentile tables for $q_c$ and $f_s$ measurements. First, a layer sequence is sampled with a Markov chain over the ten layer types. The chain follows a fixed top-to-bottom ordering derived from the real profiles, so no type repeats within a profile. Layer thicknesses and total depth are resampled from the real profiles. Second, the signal within each layer is drawn from a bivariate Gaussian AR(1) process and mapped to $q_c$ and $f_s$ values through that layer type's quantile function. The layers are then concatenated and the samples around each boundary are averaged.

The labels in this dataset are lithostratigraphic units, i.e. geological formations, whereas the labels in the real dataset are the dominant soil type at each step.

\section{Training details and $\lambda$ hyperparameters}
\label{app:details}
Every model is run with three seeds on a fixed data split. TabPFN-3.5 uses its default inference settings with an ensemble of 4 estimators. XGBoost uses learning rate $0.05$, maximum depth 6 and row and column subsampling of $0.8$. It grows up to 2,000 trees and stops early on the validation log-loss. Random forest uses 500 trees and the scikit-learn defaults otherwise.

Regarding the neural models: They are trained with Adam on a cross-entropy objective. The learning rate is halved when the validation loss plateaus, training stops early when it no longer improves, and the weights with the lowest validation loss are kept. InceptionTime keeps its default architecture and we add weight decay and dropout. U-Time is trained on random crops of 1,024 steps (batch size 16, learning rate $10^{-3}$, 16 initial filters, pooling factors 4/4/4/2). We replace its Dice loss with cross-entropy so that its objective matches the other networks. MS-TCN++ follows the documented configuration. Its truncated-MSE smoothing term has weight $0.15$, or $0$ in the cross-entropy-only variant.

For the decoder, the switch penalty $\lambda$ is selected from
$\Lambda = \{0, 0.5, 1, 2, 5, 10, 20, 30, 50, 70, 100, 150, 200, 300, 500\}$
separately for each model, feature set and seed, by the mean boundary F1 on the validation set. With $\lambda = 0$ the decoder reduces to the per-step argmax.

\section{Further metrics}
\label{app:metrics}
Tables~\ref{tab:appendix_synthetic} and~\ref{tab:appendix_real} complement the segmental F1 of Table~\ref{tab:main} with four further metrics, for the same models and the decoder setting of Section~\ref{sec:decoding}.
\emph{Per-step accuracy} is the fraction of correctly labelled steps.
\emph{Boundary F1} counts a predicted change point as correct if it lies within $\pm$50 steps of a true one, with each true change point matched at most once.
The \emph{number of segments} is the mean number of predicted segments per profile, with the ground truth given in the last row.
The \emph{Hausdorff distance} is the largest distance, in steps, from any true change point to its nearest predicted one, or the reverse.
All scores are averaged over the test profiles and reported as mean $\pm$ std over three seeds.

\begin{table*}[hbt!]
\centering
\small
\begin{tabular}{l cccc}
\toprule
Model & Accuracy $\uparrow$ & Boundary F1 $\uparrow$ & Segments & Hausdorff $\downarrow$ \\
\midrule
\multicolumn{5}{l}{\emph{With the decoder of Section~\ref{sec:decoding}}} \\
\midrule
TFM (ours)                 & \textbf{0.882 $\pm$ 0.010} & \textbf{0.912 $\pm$ 0.006} & 4.25 $\pm$ 0.13 & \textbf{63.8 $\pm$ 7.5} \\
\cmidrule(lr){1-5}
XGBoost (4k)               & 0.861 $\pm$ 0.012 & 0.879 $\pm$ 0.050 & 4.06 $\pm$ 0.38 & 97.7 $\pm$ 31.3 \\
XGBoost (full)             & 0.847 $\pm$ 0.010 & 0.839 $\pm$ 0.032 & 3.79 $\pm$ 0.18 & 113.3 $\pm$ 13.9 \\
Random forest (4k)         & 0.878 $\pm$ 0.012 & 0.870 $\pm$ 0.036 & 3.98 $\pm$ 0.24 & 98.8 $\pm$ 16.5 \\
Random forest (full)       & 0.876 $\pm$ 0.003$^\dagger$ & 0.856 $\pm$ 0.010$^\dagger$ & 3.84 $\pm$ 0.02 & 108.4 $\pm$ 4.1 \\
InceptionTime              & 0.846 $\pm$ 0.019 & 0.852 $\pm$ 0.017 & 4.12 $\pm$ 0.43 & 108.6 $\pm$ 8.4 \\
\cmidrule(lr){1-5}
U-Time                     & 0.851 $\pm$ 0.003 & 0.853 $\pm$ 0.011 & 4.07 $\pm$ 0.19 & 95.5 $\pm$ 6.2 \\
MS-TCN++ (CE only)         & 0.815 $\pm$ 0.018 & 0.769 $\pm$ 0.017 & 4.60 $\pm$ 0.27 & 110.1 $\pm$ 4.5 \\
MS-TCN++ (CE + smoothing)  & 0.837 $\pm$ 0.023 & 0.750 $\pm$ 0.037 & 4.12 $\pm$ 0.28 & 113.3 $\pm$ 23.5 \\
\midrule

Ground truth               & -- & -- & 4.30 & -- \\
\bottomrule
\end{tabular}
\caption{All metrics on the synthetic test profiles, mean $\pm$ std over three seeds: per-step accuracy, boundary F1 with a tolerance of $\pm$50 steps, mean number of predicted segments per profile and symmetric Hausdorff distance between the true and predicted change points, in steps. Best per column in bold; $^\dagger$ denotes not significantly worse than the best (two-sided Wilcoxon signed-rank test, $p \geq 0.05$).}
\label{tab:appendix_synthetic}
\end{table*}

\begin{table*}[hbt!]
\centering
\small
\begin{tabular}{l cccc}
\toprule
Model & Accuracy $\uparrow$ & Boundary F1 $\uparrow$ & Segments & Hausdorff $\downarrow$ \\
\midrule
\multicolumn{5}{l}{\emph{With the decoder of Section~\ref{sec:decoding}}} \\
\midrule
TFM (ours)                 & \textbf{0.503 $\pm$ 0.016} & 0.394 $\pm$ 0.014$^\dagger$ & 4.63 $\pm$ 1.11 & 497.6 $\pm$ 6.7$^\dagger$ \\
\cmidrule(lr){1-5}
XGBoost (4k)               & 0.464 $\pm$ 0.023 & 0.359 $\pm$ 0.038$^\dagger$ & 4.74 $\pm$ 1.09 & 508.2 $\pm$ 31.2 \\
XGBoost (full)             & 0.445 $\pm$ 0.004 & 0.389 $\pm$ 0.022$^\dagger$ & 5.28 $\pm$ 1.05 & 518.0 $\pm$ 15.7$^\dagger$ \\
Random forest (4k)         & 0.467 $\pm$ 0.012 & 0.374 $\pm$ 0.015$^\dagger$ & 5.08 $\pm$ 1.02 & 498.9 $\pm$ 9.8$^\dagger$ \\
Random forest (full)       & 0.458 $\pm$ 0.002 & 0.403 $\pm$ 0.014$^\dagger$ & 4.93 $\pm$ 0.87 & \textbf{489.5 $\pm$ 8.4} \\
InceptionTime              & 0.462 $\pm$ 0.014 & \textbf{0.412 $\pm$ 0.005} & 5.61 $\pm$ 0.99 & 492.5 $\pm$ 34.5$^\dagger$ \\
\cmidrule(lr){1-5}
U-Time                     & 0.451 $\pm$ 0.029$^\dagger$ & 0.314 $\pm$ 0.016 & 3.82 $\pm$ 0.39 & 590.2 $\pm$ 20.6 \\
MS-TCN++ (CE only)         & 0.421 $\pm$ 0.055 & 0.337 $\pm$ 0.025 & 4.54 $\pm$ 0.53 & 563.3 $\pm$ 96.8 \\
MS-TCN++ (CE + smoothing)  & 0.478 $\pm$ 0.023$^\dagger$ & 0.328 $\pm$ 0.015 & 4.14 $\pm$ 0.25 & 522.8 $\pm$ 21.5 \\
\midrule
Ground truth               & -- & -- & 4.54 & -- \\
\bottomrule
\end{tabular}
\caption{All metrics on the real test profiles (held-out region), mean $\pm$ std over three seeds: per-step accuracy, boundary F1 with a tolerance of $\pm$50 steps, mean number of predicted segments per profile and symmetric Hausdorff distance between the true and predicted change points, in steps. Best per column in bold; $^\dagger$ denotes not significantly worse than the best (two-sided Wilcoxon signed-rank test, $p \geq 0.05$, over site profiles).}
\label{tab:appendix_real}
\end{table*}

\section{Ablation of input features}
\label{app:input_ablation}
We argue that temporal information is necessary for a TFM to accurately perform subsurface stratification. To challenge this assumption, we compare the performance of the TFM given different types of input: the window features (raw measurements of time step $t$, rolling stds of those, and the tsfresh features of the window around $t$), only $q_c$ and $f_s$ at $t$, and the same plus a running index. The last two include no information about neighbouring steps, and the latter of those only positional information through the index. For all three, we compare using the decoding component introduced in Section~\ref{sec:decoding}. 

On synthetic data, where we try to identify lithostratigraphic units, temporal information is essential, since segmental F1 drops from 0.865 to 0.341 and adding the running index does not significantly improve performance. On the real data, of soil type segmentation task, every input scores lower, as this task is harder, and the differences between the input variations are smaller. 
Temporal information is important for the approach to be accurate on the synthetic data, whereas on the task on real data that information seems to be less significant, but still the approach performs slightly better when using the window features.

\begin{figure}[t]
    \centering
    \includegraphics[width=\columnwidth]{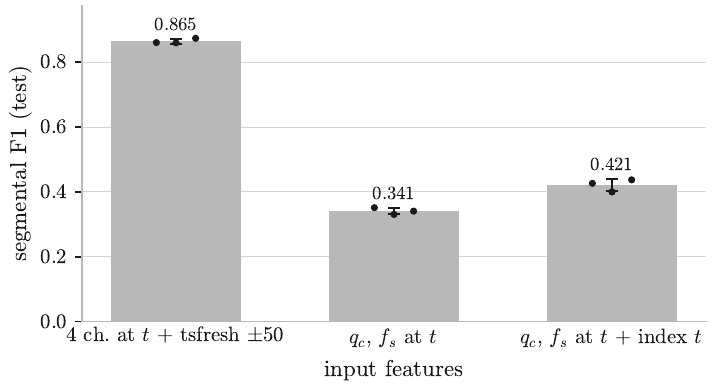}
    \includegraphics[width=\columnwidth]{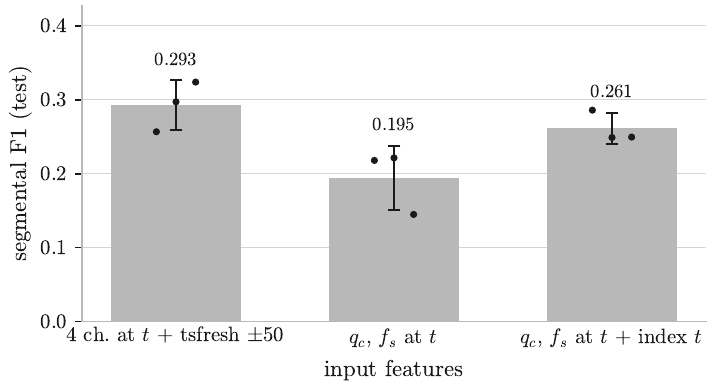}
    \caption{Segmental F1 of TabPFN-3.5 on the test profiles for three inputs, with the decoder of Section~\ref{sec:decoding}. The middle and right bars contain no information about neighbouring steps. top: synthetic data, bottom: real data on held-out region.}
\end{figure}

\end{document}